\documentclass{article}

\usepackage{PRIMEarxiv}

\usepackage[utf8]{inputenc} 
\usepackage[T1]{fontenc}    
\usepackage{hyperref}       
\usepackage{orcidlink}
\newcommand{\myorcid}[1]{{\hypersetup{hidelinks}\orcidlink{#1}}}

\usepackage{url}            
\usepackage{booktabs}       
\usepackage{amsfonts}       
\usepackage{nicefrac}       
\usepackage{microtype}      
\usepackage{lipsum}
\usepackage{fancyhdr}       
\usepackage{graphicx}       
\usepackage{xcolor}         
\newcommand{\adni}[1]{{\color{black}#1}} 
\graphicspath{{media/}}     

\title{Multimodal Deep Feature Generation for the Categorization of Alzheimer's Disease Using MRI and PET Images
}

\makeatletter
\def\@fnsymbol#1{\ensuremath{\ifcase#1\or *\or **\or \ddagger\or
   \mathsection\or \mathparagraph\or \|\or \dagger\dagger
   \or \ddagger\ddagger \else\@ctrerr\fi}}
\makeatother

\author{
  Metin Sagik$^{1}$ ~\myorcid{0000-0003-3237-4536} \qquad \\
  Department of Electrical and Electronics Engineering \\
  Izmir Institute of Technology \\
  Izmir, Türkiye\\
  \texttt{metinsagik@iyte.edu.tr} \\
  \And
  Mehmet Zubeyir Unlu$^{2}$ ~\myorcid{0000-0003-1605-0160} \qquad \\
  Department of Electrical and Electronics Engineering \\
  Izmir Institute of Technology \\
  Izmir, Türkiye\\
  \texttt{zubeyirunlu@iyte.edu.tr} \\
  \And
  Abdurrahman Gumus$^{1,}$\thanks{Corresponding author} \hspace{0pt}~\myorcid{0000-0003-2993-5769} \\
  Department of Computer Engineering \\
  Isparta University of Applied Sciences \\
  Isparta, Türkiye\\
  \texttt{abdurrahmangumus@isparta.edu.tr} \\
  \\
  \adni{for the Alzheimer's Disease Neuroimaging Initiative} \thanks{
  \adni{Data used in preparation of this article were obtained from the Alzheimer's Disease Neuroimaging Initiative (ADNI) database (adni.loni.usc.edu). As such, the investigators within the ADNI contributed to the design and implementation of ADNI and/or provided data but did not participate in analysis or writing of this report. A complete listing of ADNI investigators can be found at: \url{http://adni.loni.usc.edu/wp-content/uploads/how_to_apply/ADNI_Acknowledgement_List.pdf}}}
}

\begin{document}
\maketitle

\begin{abstract}
Alzheimer's disease (AD) is a degenerative brain disease, the most common cause of dementia worldwide, for which early and accurate diagnosis is critical to slow down the progression and improve the outcomes for patients. Most deep learning methods for AD categorization use a single imaging modality, which limits their diagnostic potential. This study aims to develop a multimodal deep learning framework to integrate structural MRI and PET brain images to improve three-class classification of Alzheimer's disease (AD), mild cognitive impairment (MCI), and cognitively normal (CN) subjects. We propose the multimodal deep feature generation (Multimodal-DFG), where an ensemble of three pretrained vision transformer backbones (Swin Transformer, SwinV2, and MaxViT) is used to extract deep feature representations from each modality. The per-modality features are concatenated and fused across modalities, and the most informative features are selected using iterative neighborhood component analysis (INCA). The selected features are classified with a multi-layer perceptron (MLP) classifier. All experiments use the ADNI dataset (600 images from 30 participants) and are evaluated with 5-fold cross-validation under patient-level splits. We systematically compare frozen feature extraction (FE) with end-to-end fine-tuning (FT). The proposed multimodal fusion with INCA feature selection (Scenario~2) obtained the best overall results, with a 5-fold average accuracy of 75.50\% (SD 13.03; best of five folds 93.33\%) and a 5-fold mean AUC of 0.9265 under fine-tuning. The proposed configuration outperformed the single-modality INCA baselines, which achieved 68.67\% (MRI-only) and 60.33\% (PET-only). In nearly all configurations, fine-tuning outperformed frozen feature extraction by roughly 4--21 percentage points depending on backbone and modality; the only exception was SwinV2 on PET, where the two settings were comparable (FE 60.00\% vs.\ FT 57.83\%). Our results show that multimodal fusion of MRI and PET features, together with INCA-based feature selection, improves the three-class classification of AD compared with using a single modality and is competitive among multimodal feature-fusion methods within a rigorous, leakage-controlled, patient-level 5-fold evaluation.
\end{abstract}


\section{Introduction}

Alzheimer's disease (AD) is the most frequent form of dementia and one of the most serious public health problems of our time. The World Health Organization estimates that approximately 55 million people worldwide live with dementia, with AD accounting for 60--70\% of all cases \cite{livingston2024dementia}. This figure is projected to rise to about 139 million by 2050 \cite{nichols2022estimation}. The condition causes a gradual loss of memory, reasoning, and the ability to perform routine tasks, imposing a substantial burden on patients, families, caregivers, and healthcare systems. The number of affected people is growing rapidly with aging populations, so accurate and early diagnostic tools are a vital medical need.

AD advances through well-recognized clinical stages \cite{jack2018nia}. In the early stage, individuals are classified as cognitively normal (CN), showing no evidence of cognitive impairment. In some people, as the disease progresses, they may go through a transitional stage called mild cognitive impairment (MCI), where they experience memory and thinking problems greater than normal for a person's age but not severe enough to interfere significantly with daily life. Not all individuals with MCI develop AD, although MCI is a major risk factor \cite{petersen2009mild,mitchell2009rate}. In the final stage, cognitive impairment becomes severe enough to compromise independence and everyday function. Early diagnosis, especially at the MCI stage, is important because the interventions applied at this moment can delay progression and improve quality of life \cite{kong2022multimodal}. The clinical diagnosis of AD is based mainly on cognitive assessment, detailed medical history, and neuroimaging findings. However, these methods can be subjective and may not detect subtle changes in the early stages of the disease. Therefore, it is highly desirable to develop objective, reliable, and automated diagnostic methods to accurately classify CN, MCI, and AD subjects.

Neuroimaging has been one of the most powerful tools for early diagnosis and staging of AD. Magnetic Resonance Imaging (MRI) provides high-resolution images of brain anatomy, enabling detection of characteristic features such as hippocampal atrophy and cortical thinning \cite{suk2014hierarchical,scheltens2016alzheimer}. Positron Emission Tomography (PET) offers complementary functional information by visualizing metabolic activity and amyloid burden, allowing identification of pathological changes at the molecular level, often before structural changes become apparent \cite{shi2017multimodal,herholz2007positron}. These two modalities provide different and complementary information about the disease, and thus their joint use is very promising for more accurate and robust classification of AD stages. The integration of structural and functional imaging data may provide a more complete understanding of the disease process and may allow for earlier detection and more informed treatment decisions.

In the last decade, recent advances in deep learning (DL) have shown great success in automatic disease diagnosis for medical image analysis \cite{lecun2015deep}. One of the first DL architectures that showed strong performance in medical imaging was convolutional neural networks (CNNs) \cite{litjens2017survey,zhou2021review}. Recently, vision transformers (ViTs) have gained considerable attention as they consider long-range dependencies by self-attention \cite{shamshad2023transformers}, rather than the local receptive fields of CNNs. This property is well suited to neuroimaging, where disease-related changes may occur across multiple brain regions whose spatial relationships carry diagnostic information \cite{dosovitskiy2020image,vaswani2017attention}. Most of the existing DL studies for AD classification are based on a single modality, while multimodal approaches that combine structural and functional imaging present a strong opportunity to provide a more complete picture of the disease state \cite{odusami2023explainable,castellano2024automated}. The problem is how to combine heterogeneous data sources in an effective way, while keeping the unique information that each modality provides.

The fusion of multimodal data can be categorized into three levels, namely early (input) fusion, middle (joint) fusion, and late (output) fusion \cite{baltruvsaitis2018multimodal}. Early fusion merges raw or processed data before training a model, but it can be influenced by noise from heterogeneous inputs. Late fusion merges the predictions of separate models per modality and is more robust to noise but can miss cross-modal interactions. Middle fusion merges intermediate feature representations and has gained popularity as it can exploit complementary information while preserving the learning of modality-specific features \cite{zhang2020multi}. The selection of the fusion strategy significantly affects the quality of the final multimodal representation and, as a result, the classification performance. This has led to an increasing interest in effective multimodal fusion techniques, which can exploit the advantages of each modality while reducing their limitations.

\subsection{Related Works}\label{subsec:related}

Following the early/middle/late taxonomy introduced above, we review representative AD-fusion work in each category below and then summarize related graph-based, vision-language, and vision-transformer approaches, highlighting their reported performance and limitations.

In the traditional sense, early-fusion methods concatenate raw or preprocessed features from multiple modalities and then train a single model. This approach is interpretable and can capture complementary information across modalities, but it is sensitive to the quality of the feature extractors and is prone to overfitting due to the high dimensionality of the features. For example, Liu et al.\ adopted an early-fusion framework on 331 ADNI subjects \cite{liu2014hierarchical} and reported 91.40\% accuracy for AD vs.\ CN and 82.10\% for CN vs.\ MCI. Song et al.\ used an input-fusion method on 381 subjects, with 94.11\% and 85.00\% accuracy for AD vs.\ CN and CN vs.\ MCI, respectively \cite{song2021effective}. Kong et al.\ applied input fusion on 370 subjects, achieving 93.21\% accuracy for the AD vs.\ CN task \cite{kong2022multimodal}. These studies show that early fusion can perform strongly, but the high dimensionality of concatenated features and the noise in heterogeneous inputs can limit generalization, especially for small datasets. As a result, there is a need for more sophisticated fusion strategies that can effectively integrate multimodal information while mitigating the risks of overfitting and noise sensitivity.

Middle fusion has become increasingly popular. It synthesizes the useful information of different sources and allows each modality to maintain its characteristics, fusing features at an intermediate level. Suk et al.\ investigated a single-level intermediate-fusion approach and achieved 95.35\% on 398 subjects \cite{suk2014hierarchical}. Zhang et al.\ reported 98.47\% on 392 subjects for AD vs.\ CN classification \cite{zhang2019multi}. Recently, Abdelaziz et al.\ reported 98.24\% single-level fusion accuracy on 959 subjects \cite{abdelaziz2021alzheimer}. The main challenge with middle fusion is the need to design architectures that can effectively learn complementary representations from each modality while avoiding overfitting, particularly on small datasets. This has led to the exploration of various network designs, including attention mechanisms and multi-scale feature integration, to enhance the fusion process and improve classification performance. Therefore, middle fusion is still a hot research topic, and there is a need to find more effective and robust ways to fuse multimodal data for AD classification.

In late-fusion approaches, the models are trained independently for each modality, and their predictions are combined using a meta-learner. Hierarchical fusion strategies fuse features at different levels and can achieve 95.21\% accuracy for AD vs.\ CN \cite{zhang2020multi}. These approaches can be more robust to noise and modality-specific biases, but they may require careful design of the meta-learner and can be computationally intensive. The selection of a fusion strategy should take into account the specific characteristics of the dataset, the modalities involved, and the desired trade-off between interpretability, robustness, and performance. Besides, the absence of standardized evaluation protocols and benchmark datasets in the AD domain introduces challenges in conducting direct comparisons of different fusion strategies, highlighting the necessity for more comprehensive and systematic studies. Therefore, there is a growing interest in developing hybrid fusion strategies that combine the strengths of early, middle, and late fusion to achieve better performance and generalization in multimodal AD classification tasks.
 
Brain connectivity is modeled as a graph in a Graph Neural Network (GNN) \cite{kipf2016semi,parisot2018disease}. GNNs need less feature engineering and are robust to missing data. Nevertheless, too many graph layers can lead to over-smoothing (homogenization). Joint-embedding models such as Vision Language Models (VLMs) demand large training corpora and significant computation \cite{radford2021learning,li2023blip}. The absence of benchmark datasets in the AD domain presently hampers their robust evaluation. Deep learning models based on pretrained ViTs have also been employed for AD staging from imaging \cite{shamrat2023alzheimernet}.

The original ViT was proposed by Dosovitskiy et al.\ \cite{dosovitskiy2020image}. Liu et al.\ presented the Swin Transformer with shifted-window self-attention \cite{liu2021swin} and SwinV2 for higher resolutions \cite{liu2022swin}. Tu et al.\ proposed MaxViT, which combines global and local attention \cite{tu2022maxvit}. These models can extract rich, generalizable representations from neuroimaging data with limited training samples by transfer learning from large-scale vision datasets such as ImageNet \cite{atasever2023comprehensive,raghu2019transfusion}. The integration of multiple ViT architectures for deep feature generation and their fusion for multimodal AD classification is still an insufficiently explored research direction.

\subsection{Literature Gaps}\label{subsec:gaps}

Despite the remarkable progress in multimodal deep learning for AD classification, several gaps remain that directly motivate the present study:

\begin{itemize}
\item \textbf{Gap 1: Single-modality focus.} Most deep learning studies are based on either MRI or PET, ignoring the complementary information between structural and functional imaging.
\item \textbf{Gap 2: Limited multi-backbone ViT ensembles.} The combined use of Swin, SwinV2, and MaxViT has not been systematically studied for the generation of AD deep features.
\item \textbf{Gap 3: Under-explored feature selection.} The application of improved feature selection algorithms such as INCA to high-dimensional multimodal ViT features has not been reported.
\item \textbf{Gap 4: Data-leakage concerns.} Many multimodal studies do not confirm patient-matched, leakage-free splits across modalities.
\end{itemize}

\subsection{Motivation and Study Outline}\label{subsec:motivation}

The literature gaps mentioned above highlight the need for a multimodal deep learning framework that effectively combines MRI and PET data, utilizes multiple ViT backbones for feature extraction, employs sophisticated feature selection techniques, and maintains patient-level data integrity. The current study aims to fill these gaps by proposing the Multimodal-DFG framework, whose components and contributions are itemized in Section~\ref{subsec:contributions}. Section~\ref{sec:methods} describes the dataset and the proposed framework; Section~\ref{sec:results} presents the results; Section~\ref{sec:discussion} provides discussion and analysis; and Section~\ref{sec:conclusion} concludes the study.

\subsection{Novelties and Contributions}\label{subsec:contributions}

In this study, we propose the Multimodal-DFG framework, a multimodal approach that combines MRI and PET imaging data for three-class AD classification. The framework extracts deep features from each modality using an ensemble of three pre-trained ViT architectures (Swin, SwinV2, and MaxViT). The per-modality features are concatenated and fused across modalities, refined by INCA feature selection, and classified with an MLP classifier. The framework is comprehensive and tested with 5-fold cross-validation. Our key contributions for this study are the following:

\begin{itemize}
\item The multimodal DFG framework using three complementary ViT architectures (Swin, SwinV2, and MaxViT) for extracting deep features from both MRI and PET.
\item Inclusion of an iterative neighborhood component analysis (INCA) feature selector for dimensionality reduction and removal of redundant information that improves classifier efficiency on fused multimodal features.
\item A systematic comparison of frozen feature extraction (FE) versus end-to-end fine-tuning (FT) across every pipeline configuration.
\item A comprehensive leakage-controlled 5-fold cross-validation ablation (backbones $\rightarrow$ single-modality ensembles $\rightarrow$ multimodal fusion) showing competitive performance among multimodal feature-fusion approaches within a rigorous, patient-level three-class evaluation.
\end{itemize}

\section{Materials and Methods}\label{sec:methods}
\subsection{Dataset}\label{subsec:dataset}

\adni{Data used in the preparation of this article were obtained from the Alzheimer's Disease Neuroimaging Initiative (ADNI) database (adni.loni.usc.edu). The ADNI was launched in 2003 as a public-private partnership, led by Principal Investigator Michael W. Weiner, MD. The primary goal of ADNI has been to test whether serial magnetic resonance imaging (MRI), positron emission tomography (PET), other biological markers, and clinical and neuropsychological assessment can be combined to measure the progression of mild cognitive impairment (MCI) and early Alzheimer's disease (AD).}

In our study, we used the publicly available Alzheimer's Disease Neuroimaging Initiative (ADNI) dataset, which is one of the most commonly used datasets in AD research (\url{https://adni.loni.usc.edu/}) \cite{adni,jack2008alzheimer}. ADNI is a multi-center, longitudinal study that collects neuroimaging, clinical, genetic, and biomarker data with the goal of developing biomarkers for early detection of AD and monitoring disease progression \cite{petersen2010alzheimer}. We used structural MRI and functional PET data for subjects in three clinical groups, namely Alzheimer's Disease (AD), Mild Cognitive Impairment (MCI), and Cognitively Normal (CN). By using both modalities, the framework is able to capture structural brain changes (via MRI) and metabolic and amyloid changes (via PET) that are characteristic of AD progression. For each modality, 200 images per class were collected (20 axial slices from each of 10 patients per class), with the same patients across both modalities to ensure cross-modal consistency. In total, 30 patients (10 per class) contributed 1200 images (600 MRI images and 600 PET images). The class distribution is summarized in Table~\ref{tab:dataset}. To prevent data leakage, patient identities were tracked across all splits \cite{kaufman2012leakage}: no patient appearing in a training fold was included in the corresponding test fold. k-fold cross-validation ($k=5$) with an 80\% training and 20\% test split was used in each fold.

\begin{table}[htbp]
\caption{Dataset distribution across classes and modalities.}
\centering
\begin{tabular}{lcccc}
\toprule
Class & Patients & MRI images & PET images & Total \\
\midrule
AD (Alzheimer's Disease)        & 10 & 200 & 200 & 400 \\
CN (Cognitively Normal)         & 10 & 200 & 200 & 400 \\
MCI (Mild Cognitive Impairment) & 10 & 200 & 200 & 400 \\
\midrule
Total                 & 30 & 600 & 600 & 1200 \\
\bottomrule
\end{tabular}
\label{tab:dataset}
\end{table}

\subsection{Image Modalities}\label{subsec:modalities}

\begin{figure}[htbp]
\centering
\includegraphics[width=0.6\textwidth]{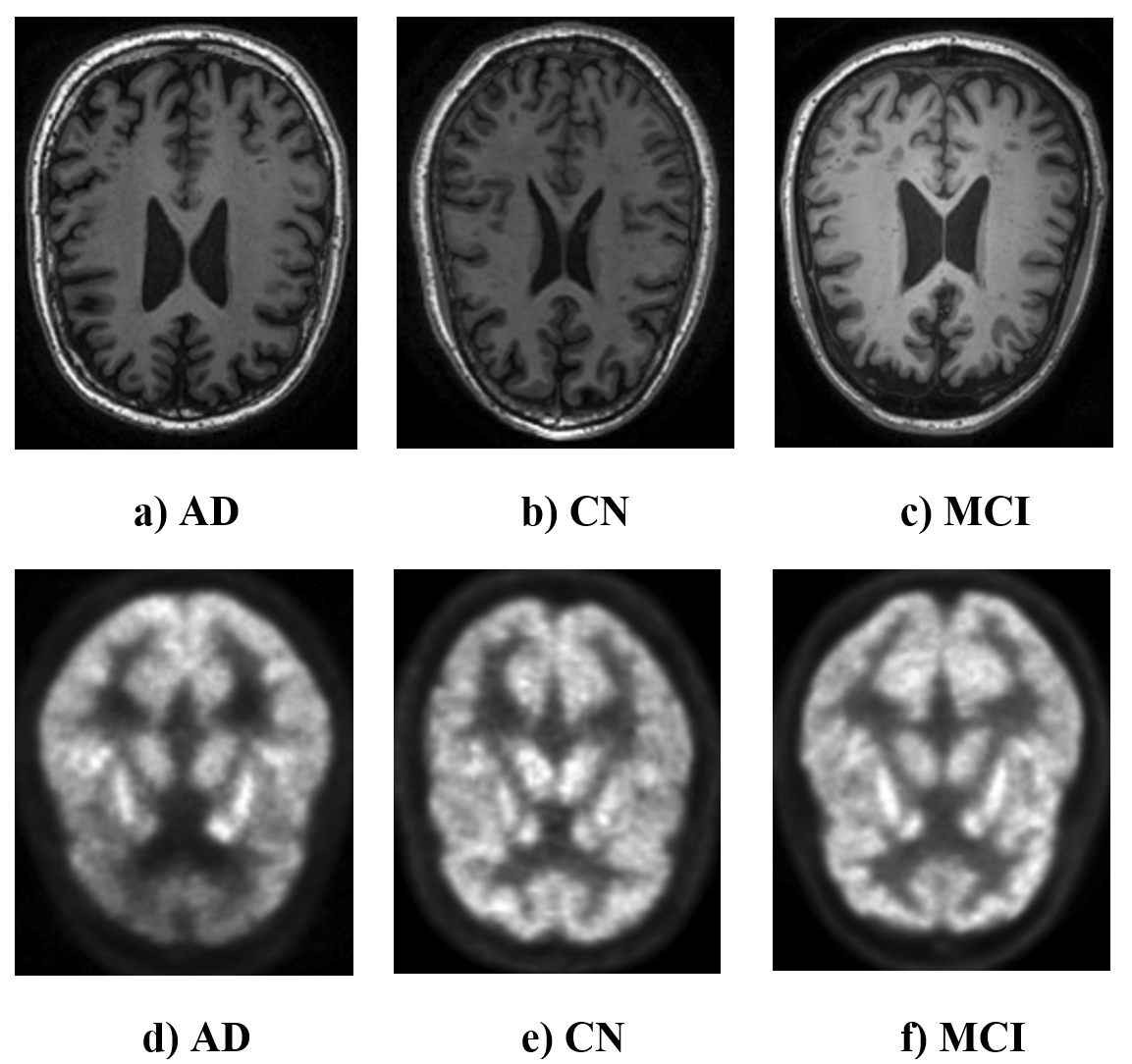}
\caption{Representative brain images from the study dataset. The top row shows structural MRI scans of (a) Alzheimer's disease (AD), (b) cognitively normal (CN), and (c) mild cognitive impairment (MCI) subjects. The bottom row shows corresponding PET scans of (d) AD, (e) CN, and (f) MCI subjects.}\label{fig:samples}
\end{figure}

All neuroimages were preprocessed to extract 2D axial slices, resulting in 2D MRI and 2D PET images, as shown in Figure~\ref{fig:samples}. For each modality, slices were resized and normalized prior to feature extraction, and the dataset was organized to keep the three classes balanced across training and test splits. The MRI images provide the structural information of the brain, and the PET images provide the functional information of the metabolic activity and amyloid deposition. The combination of these two modalities provides a more comprehensive assessment of the disease state, as structural changes may not always correlate directly with functional changes. The proposed framework aims to improve classification accuracy and robustness in distinguishing AD, MCI, and CN subjects by exploiting both types of information.

\subsection{Data Preprocessing and Experimental Setup}\label{subsec:preprocessing}

\begin{figure}
\centering
\includegraphics[width=0.70\textwidth]{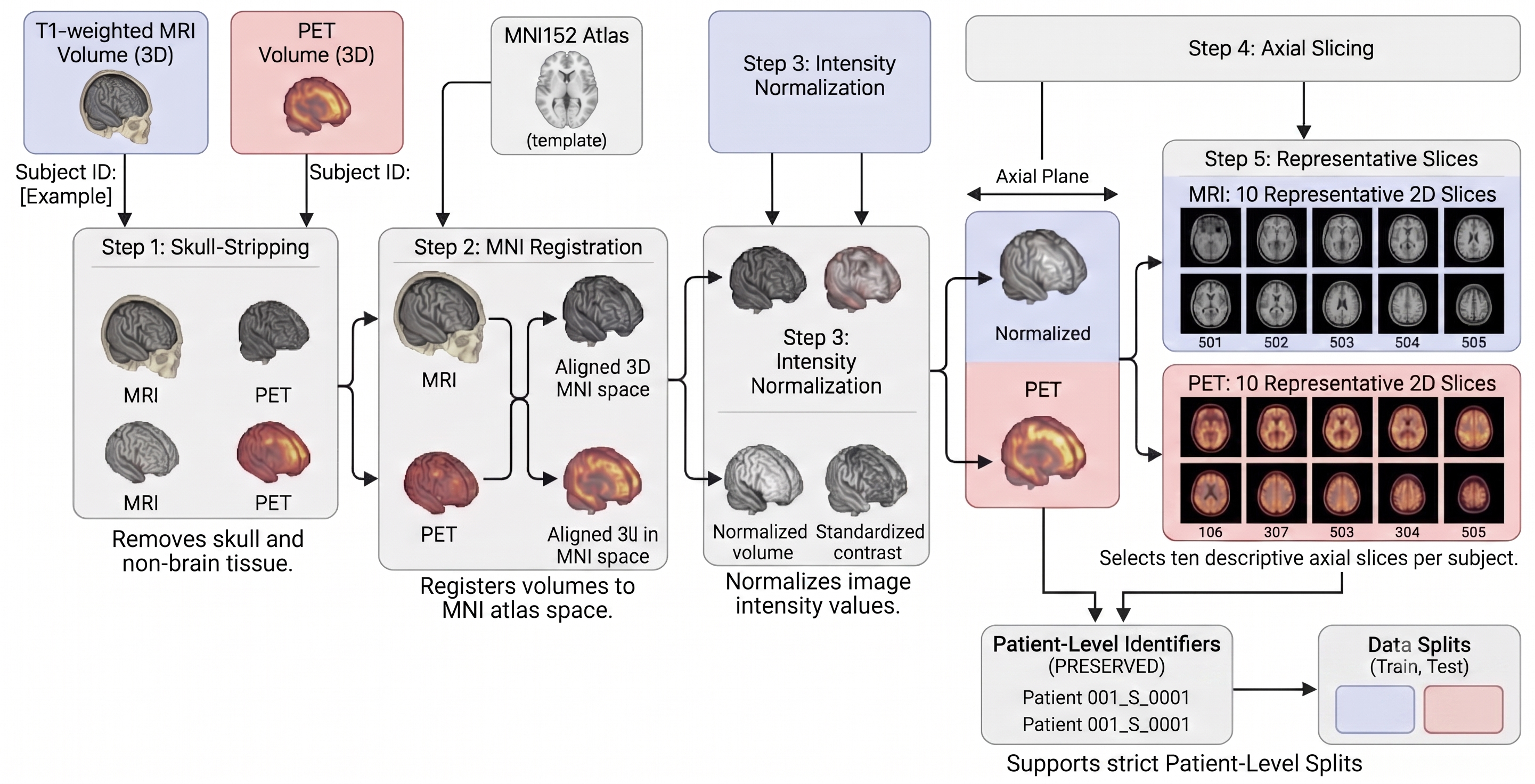}
\caption{Overview of the data preparation workflow of this study. MRI and PET images were downloaded from the ADNI database in their preprocessed form, using standard ADNI preprocessing procedures, including skull stripping, spatial registration, intensity normalization, and quality control. ADNI performed these preprocessing operations prior to data release, and the present study did not repeat them. The study-specific preparation steps included preserving subject identifiers, selecting representative image slices, and constructing subject-independent training and test sets for model development and evaluation.}\label{fig:dataprep}
\end{figure}

To prepare the raw neuroimaging data for deep-learning feature extraction, a systematic preprocessing pipeline was applied as shown Figure~\ref{fig:dataprep}. We used standard ADNI procedures to preprocess the MRI and PET images, including skull stripping, spatial registration to the MNI atlas, intensity normalization, and quality control. ADNI performed these operations before releasing the data, and we did not repeat them here. The preparation steps specific to the study were preservation of subject identifiers, selection of representative axial slices, and construction of subject-independent training and test sets. All 2D slices were resized to $224 \times 224$ pixels for compatibility with the ViT models.

\begin{table}[htbp]
\caption{Summary of the proposed study configurations and training hyperparameters used in the experiments.}
\centering
\begin{tabular}{ll}
\toprule
Configuration & Value \\
\midrule
Resize image            & $224 \times 224$ \\
Split ratio             & 5-fold CV (80\% train, 20\% test) \\
Epochs                  & 40 \\
Batch size              & 32 \\
Schedule learning rate  & StepLR (lr $= 1\mathrm{e}{-4}$, step size $=5$, $gamma =0.5$) \\
Optimizer               & Adam \\
Loss function           & Categorical cross-entropy \\
Activation function     & Softmax \\
MLP architecture        & 256 - 128 - 64 \\
Dropout                 & None \\
\bottomrule
\end{tabular}
\label{tab:hyperparams}
\end{table}

All experiments were run with a batch size of 32 on one NVIDIA RTX 4090 GPU (24~GB VRAM). The models are implemented in PyTorch with transfer learning initialization from ImageNet pretrained weights. The main hyperparameters were an initial learning rate of $1\mathrm{e}{-4}$, a StepLR scheduler with step size 5 and gamma $=0.5$, a train/test split of 80/20 with $k=5$ folds, a batch size of 32, and a maximum of 40 epochs for both feature extraction training and fine-tuning training.

For the three-class classification, the Adam optimizer was used with categorical cross-entropy loss and the softmax activation function. As can be seen in the hyperparameter summary in Table~\ref{tab:hyperparams}, no other regularization techniques were applied. This setting was chosen to balance computational efficiency and model performance to effectively train and evaluate the proposed multimodal-DFG framework in the different experimental settings.

\subsection{The Proposed Multimodal-DFG Framework}\label{subsec:framework}

\begin{figure}[htbp]
\centering
\includegraphics[width=0.7\textwidth]{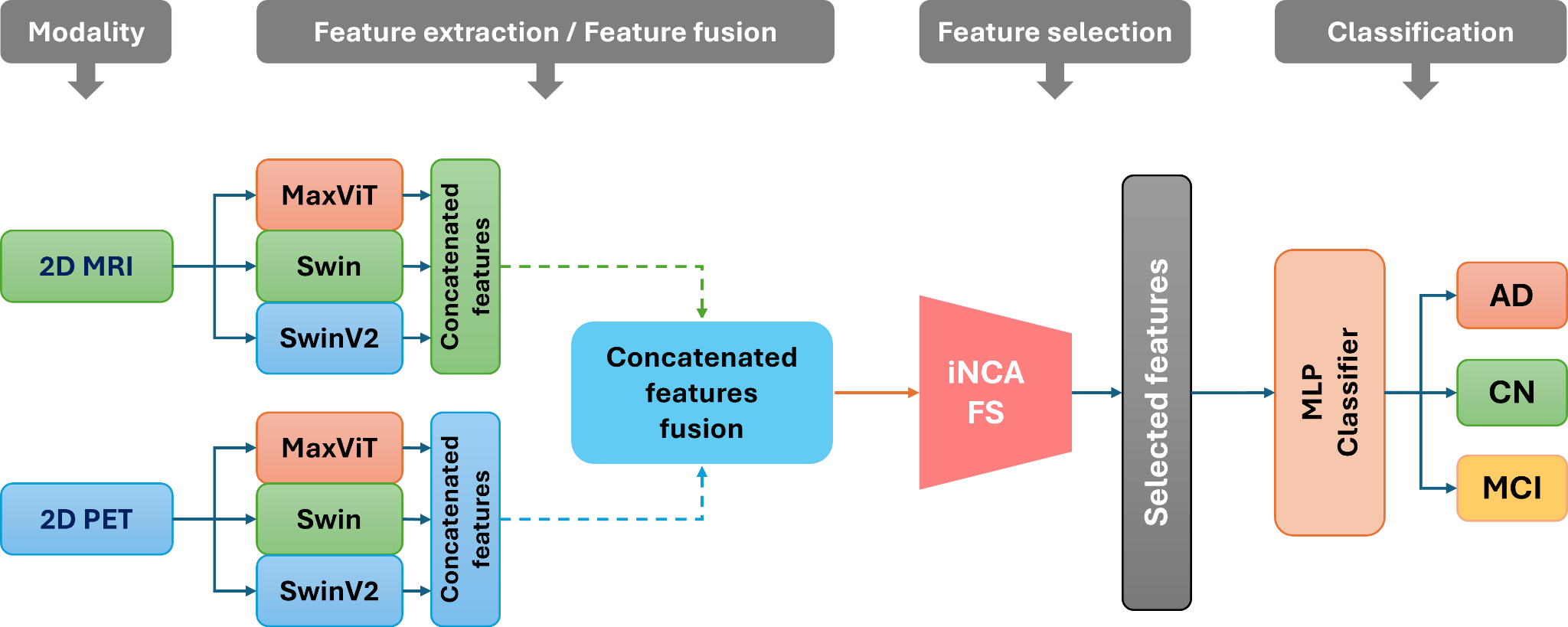}
\caption{Overview of the proposed Multimodal-DFG framework. MRI and PET images are processed by ViT ensembles separately. The extracted features from both modalities are first combined together (concatenated feature fusion), and then the best features are selected using INCA feature selection before the final classification by the MLP classifier.}\label{fig:framework}
\end{figure}

As illustrated in Figure~\ref{fig:framework}, the proposed multimodal-DFG framework consists of four stages: (1) deep feature extraction based on pretrained ViT backbones, (2) modality-wise feature concatenation, (3) multimodal feature fusion, and (4) INCA feature selection and classification.

Three ViT architectures are used as backbones. The Swin transformer model uses shifted-window self-attention, which reduces the quadratic complexity of global attention to linear complexity by hierarchically processing images with local windows and alternating shifts to allow cross-window connections \cite{liu2021swin}. The SwinV2 tranformer model generalizes this design to higher resolutions through a log-spaced continuous position bias and a cosine attention formulation \cite{liu2022swin}. The MaxViT transformer model proposes multi-axis attention, which decomposes global self-attention into local window attention and dilated global attention \cite{tu2022maxvit}. This enables the model to attend to fine-grained local tissue patterns as well as broad global structure at linear complexity, which is well suited to the multiscale features of neuroimaging.

All three backbones were initialized with ImageNet pretrained weights and used in two settings: feature extraction (FE), where the backbone weights are frozen and only the final classification layer is trained, and fine-tuning (FT), where the whole network is updated on the neuroimaging data. To assess the effect on classification performance, both settings were evaluated.

\begin{figure}[htbp]
\centering
\includegraphics[width=0.85\textwidth]{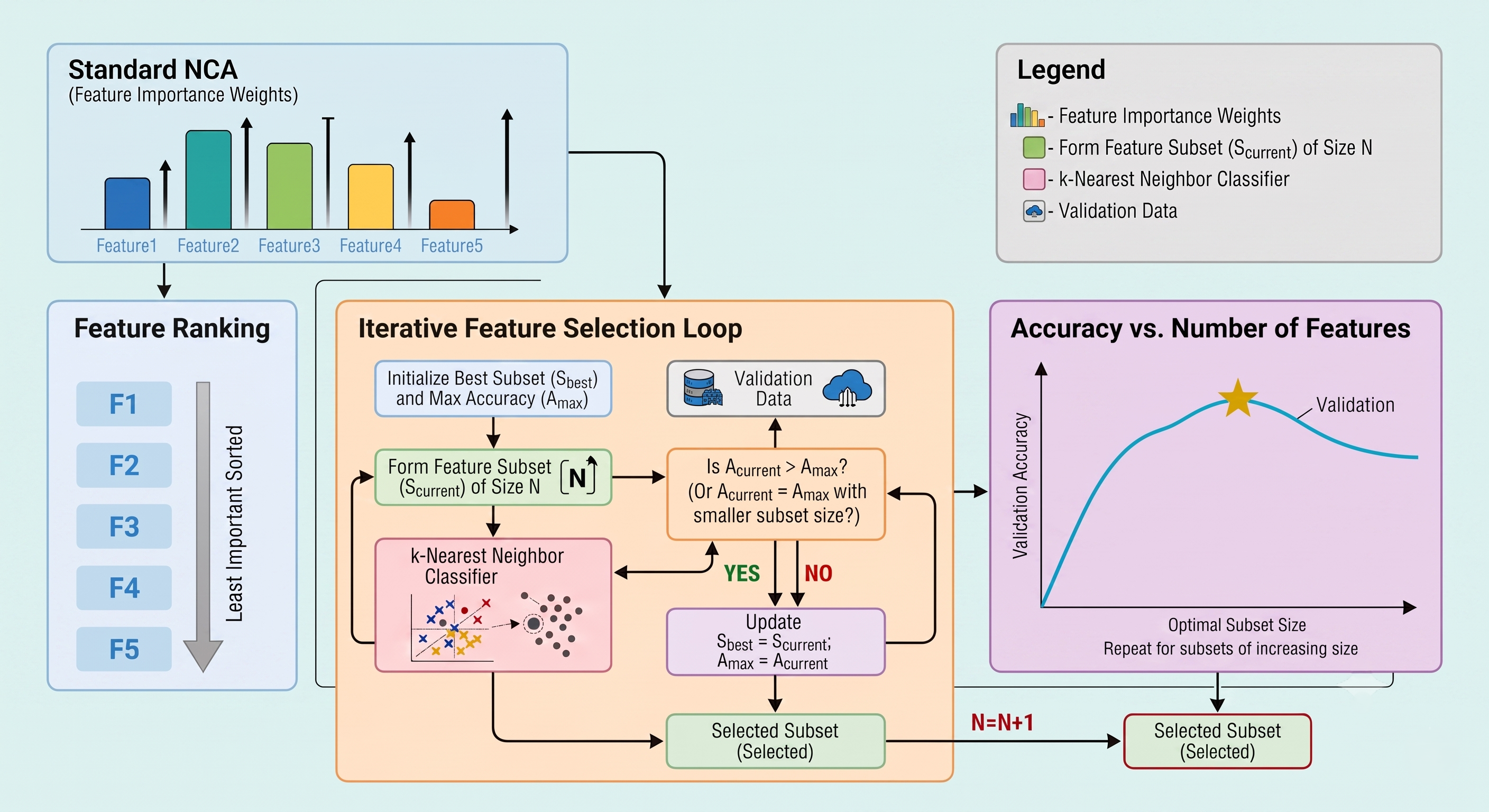}
\caption{Feature selection optimization with the INCA algorithm using the $k$-NN classifier. The basic steps of the algorithm are presented in the flowchart: initialization of the parameters and splitting of the data into training and testing sets (Stage~1) and the feature optimization loop (Stage~2). In the loop, the dimensionality is reduced using NCA (Neighborhood Components Analysis), the accuracy is calculated with the $k$-NN algorithm, and the best model is updated by finding the optimal number of features that gives the highest accuracy.}\label{fig:inca_flow}
\end{figure}

The multimodal feature vector concatenated after fusion is high-dimensional, and usually there is redundant or irrelevant information, which may decrease classifier performance and increase computational cost. To address this issue, we apply the iterative neighborhood component analysis (INCA) algorithm. Neighborhood component analysis (NCA) is a supervised metric-learning method that learns a linear transformation of the feature space to maximize a leave-one-out classification objective \cite{goldberger2004neighbourhood}. The improved iterative variant (INCA) includes enhanced regularization and a more stable optimization, which is more suitable for high-dimensional deep features \cite{tuncer2021automated}. INCA-based selection keeps only the most informative features for classification. The general workflow of the proposed INCA algorithm is illustrated in Figure~\ref{fig:inca_flow}. The first step in the data preparation phase is to split the dataset into training and testing sets. Then the algorithm enters an optimization loop where it tries different numbers of features with NCA and evaluates the classification performance with a $k$-NN classifier (with $k=3$ and the Euclidean distance metric). To avoid information leakage, the entire feature-selection search (including the choice of \texttt{num\_feat}) was performed strictly within each training fold; the held-out test fold was never used for selection, and \texttt{num\_feat} was re-selected independently for every fold. The last step is to iterate over the results, find the best model with the highest accuracy, and store it. Each backbone produces a $d$-dimensional embedding (Swin $d_1=768$, SwinV2 $d_2=768$, MaxViT $d_3=512$), so each single-modality ensemble has $768+768+512=2048$ dimensions, and the concatenated multimodal feature vector has a fused dimension of $D = 2 \times 2048 = 4096$. The number of features retained by INCA is reported per configuration in Section~\ref{sec:results}.

The main classifier is a feedforward MLP. It consists of three hidden layers with 256, 128, and 64 units, respectively, with ReLU activations and the default PyTorch (Kaiming uniform) initialization, and a softmax output layer for three-class probability estimation. It is trained with the Adam optimizer and categorical cross-entropy loss. No early stopping was used; each model was trained for a fixed 40 epochs. No additional regularization techniques were applied (consistent with Table~\ref{tab:hyperparams}).

The framework supports two configurations. In the single-modality configuration, 2D slices from either MRI or PET are processed independently; three ViT backbones (Swin, SwinV2, and MaxViT) operate on the slices, and their feature vectors are concatenated into a high-dimensional representation for that modality. In the multimodal configuration, the concatenated feature vectors from both MRI and PET are combined, fused across modalities, and passed through INCA feature selection before classification.

The overall procedure can be summarized in seven steps:
\begin{itemize}
\item \textbf{Step 1:} Collect 2D MRI and PET images from ADNI and preprocess them to a uniform resolution.
\item \textbf{Step 2:} Images are fed to each of the three pretrained vision transformer backbones in FE and FT settings.
\item \textbf{Step 3:} Deep features of the three backbones are concatenated into a comprehensive feature vector for each modality.
\item \textbf{Step 4:} The modality-specific feature vectors are concatenated to obtain a fused multimodal representation.
\item \textbf{Step 5:} INCA selects the most discriminative features.
\item \textbf{Step 6:} The selected features are classified by the MLP into the three classes of AD.
\item \textbf{Step 7:} The performance is evaluated under 5-fold cross-validation.
\end{itemize}

Performance was evaluated with accuracy, F1-score, and the area under the ROC curve (AUC). AUC provides a threshold-independent measure of discrimination and is informative for three-class tasks. For all of the above, 5-fold cross-validation was used, and the mean and standard deviation across folds are reported. Patient identities were tracked to avoid leakage.

\section{Results}\label{sec:results}

In this section, we present the results obtained from the proposed multimodal-DFG framework. The framework was evaluated in three experimental steps of increasing complexity: individual ViT backbones (Step~1), single-modality ensembles with and without INCA (Step~2), and multimodal fusion (Step~3). The results of each step are reported using 5-fold cross-validation statistics (mean $\pm$ standard deviation).

\subsection{Step 1: Vision Transformer Backbone Model Results}\label{subsec:step1}

\begin{figure}[htbp]
\centering
\includegraphics[width=0.60\textwidth]{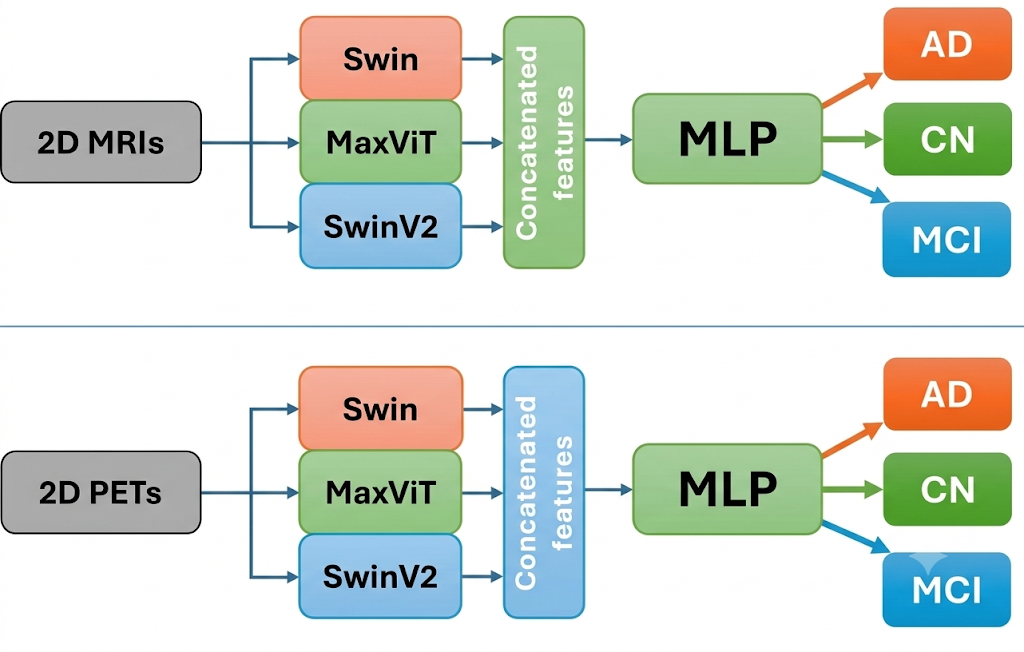}
\caption{Step~1 architecture: dual-stream setup for Alzheimer's disease classification, where 2D MRI and 2D PET images are independently processed through each of three vision transformer backbones (Swin, MaxViT, and SwinV2); each backbone is evaluated individually with an MLP head to predict AD, CN, or MCI.}\label{fig:model1}
\end{figure}

In the first step, each ViT backbone (Swin, SwinV2, and MaxViT) was evaluated independently on single-modality data (MRI and PET), under both FE and FT, using the MLP classifier. The architecture is a dual-stream architecture where 2D MRI and 2D PET images are processed individually through each backbone, as shown in Figure~\ref{fig:model1}. The goal was to evaluate the performance of each backbone individually before the ensemble.

As shown in Table~\ref{tab:step1}, fine-tuning outperformed frozen feature extraction for almost all backbones and modalities. MaxViT with fine-tuning was the best single backbone on MRI, reaching an accuracy of 74.00\%, ahead of Swin (62.17\%) and SwinV2 (60.67\%). On PET, the best single backbone was Swin with fine-tuning at 66.00\%, followed by MaxViT (58.83\%) and SwinV2 (57.83\%). The generally lower and more variable performance on PET than on MRI is consistent with the lower spatial resolution of PET slices. Importantly, no single backbone on a single modality reaches an accuracy suitable for reliable clinical use, motivating the combination of multiple backbones and modalities in the subsequent steps.

\begin{table}[htbp]
\caption{Step~1: 5-fold cross-validation results of individual backbone models (MaxViT, Swin, and SwinV2) using feature extraction (FE) and fine-tuning (FT) on MRI and PET data for three-class classification. Best test accuracy per modality in bold.}
\centering
\begin{tabular}{lllccc}
\toprule
Modality & Model & Setting & Accuracy & F1-score & AUC \\
\midrule
MRI & MaxViT & FE & $0.5417 \pm 0.1454$ & $0.5363 \pm 0.1474$ & $0.7590 \pm 0.0763$ \\
MRI & MaxViT & FT & $\mathbf{0.7400 \pm 0.1348}$ & $0.7323 \pm 0.1431$ & $0.8673 \pm 0.0913$ \\
MRI & Swin   & FE & $0.4117 \pm 0.1667$ & $0.3922 \pm 0.1553$ & $0.6049 \pm 0.1700$ \\
MRI & Swin   & FT & $0.6217 \pm 0.0798$  & $0.6083 \pm 0.0826$ & $0.7512 \pm 0.0826$ \\
MRI & SwinV2 & FE & $0.5417 \pm 0.0981$  & $0.5261 \pm 0.1160$ & $0.7190 \pm 0.0683$ \\
MRI & SwinV2 & FT & $0.6067 \pm 0.1759$ & $0.6050 \pm 0.1667$ & $0.7919 \pm 0.1545$ \\
\midrule
PET & MaxViT & FE & $0.5500 \pm 0.0950$ & $0.5349 \pm 0.1166$ & $0.7088 \pm 0.1133$ \\
PET & MaxViT & FT & $0.5883 \pm 0.0783$  & $0.5705 \pm 0.1121$ & $0.7162 \pm 0.1332$ \\
PET & Swin   & FE & $0.5400 \pm 0.1479$ & $0.5188 \pm 0.1594$ & $0.7226 \pm 0.1201$ \\
PET & Swin   & FT & $\mathbf{0.6600 \pm 0.1375}$  & $0.6427 \pm 0.1708$ & $0.7409 \pm 0.1925$ \\
PET & SwinV2 & FE & $0.6000 \pm 0.1540$ & $0.5638 \pm 0.1717$ & $0.6997 \pm 0.1577$ \\
PET & SwinV2 & FT & $0.5783 \pm 0.1312$ & $0.5630 \pm 0.1429$ & $0.6844 \pm 0.0754$ \\
\bottomrule
\end{tabular}
\label{tab:step1}
\end{table}

\subsection{Step 2: Single-Modality Baseline Results}\label{subsec:step2}

In the second step, deep features from the three ViT backbones were concatenated into one feature vector per modality (the single-modality ensemble), and the effect of the INCA feature selection was evaluated. For each modality, two single-modality scenarios were tested: the concatenated ensemble features without selection and the concatenated ensemble features with INCA applied after concatenation. The corresponding architecture extends the Step~1 architecture with an INCA feature selection module before the classifier.

\begin{figure}[htbp]
\centering
\includegraphics[width=0.70\textwidth]{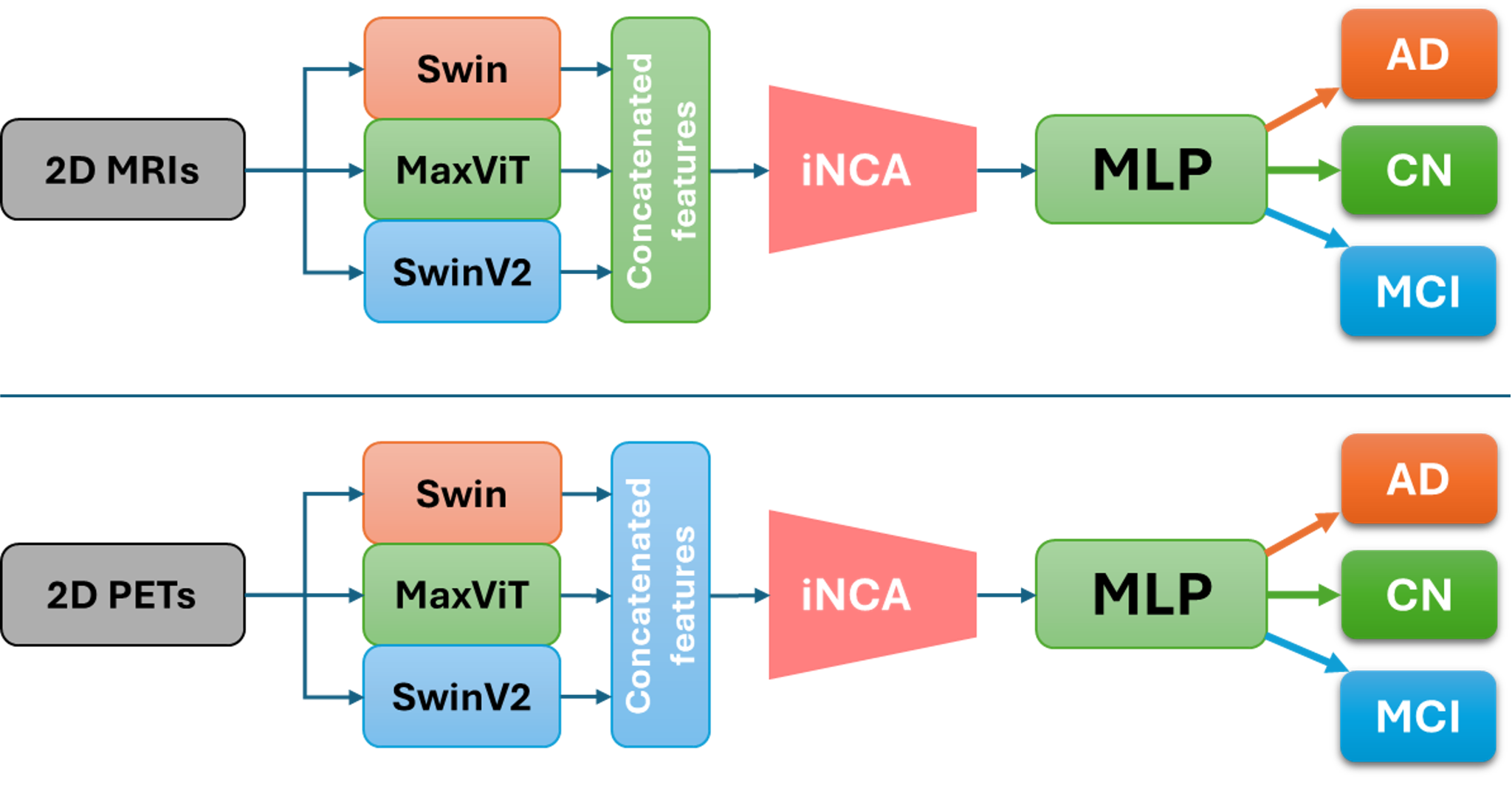}
\caption{Step~2 architecture: a deep feature fusion framework where Swin, MaxViT and SwinV2 backbones extract and concatenate features from 2D MRI and PET inputs, which are then passed through an INCA feature selection module to suppress redundant dimensions before a final MLP classifies subjects into AD, CN, or MCI.}\label{fig:model2}
\end{figure}

The architecture of the Step~2 model is shown in Figure~\ref{fig:model2}. It uses INCA to select features after concatenating the features from the three ViT backbones. The INCA module reduces the dimensionality of the concatenated feature vector by selecting the most informative features, thereby improving classification performance and reducing computational complexity.

\begin{table}[htbp]
\caption{Step~2: 5-fold cross-validation results for single-modality ensembles (MRI and PET), comparing the concatenated ensemble with INCA-selected features under FE and FT for three-class classification. Best test accuracy per modality in bold.}
\centering
\begin{tabular}{lllccc}
\toprule
Modality & Setting & Scenario & Accuracy & F1-score & AUC \\
\midrule
MRI & FE & Ensemble & $0.5567 \pm 0.1031$ & $0.5438 \pm 0.1110$ & $0.7703 \pm 0.0596$ \\
MRI & FE & INCA     & $0.5483 \pm 0.1016$ & $0.5436 \pm 0.1027$ & $0.7770 \pm 0.0575$ \\
MRI & FT & Ensemble & $0.6800 \pm 0.1139$ & $0.6765 \pm 0.1093$ & $0.8466 \pm 0.0327$ \\
MRI & FT & INCA     & $\mathbf{0.6867 \pm 0.1042}$ & $0.6786 \pm 0.1073$ & $0.8402 \pm 0.0260$ \\
\midrule
PET & FE & Ensemble & $0.5567 \pm 0.1433$ & $0.5480 \pm 0.1565$ & $0.7401 \pm 0.1419$ \\
PET & FE & INCA     & $0.5650 \pm 0.1540$ & $0.5557 \pm 0.1655$ & $0.7464 \pm 0.1497$ \\
PET & FT & Ensemble & $0.6017 \pm 0.0892$ & $0.5827 \pm 0.1249$ & $0.7003 \pm 0.1521$ \\
PET & FT & INCA     & $\mathbf{0.6033 \pm 0.0835}$ & $0.5831 \pm 0.1195$ & $0.7137 \pm 0.1482$ \\
\bottomrule
\end{tabular}
\label{tab:step2}
\end{table}

The model was evaluated in FE and FT settings, with the MLP classifier for the final classification. The 5-fold results are summarized in Table~\ref{tab:step2}. The ensemble reached 68.00\% test accuracy with fine-tuning and 55.67\% test accuracy with feature extraction on MRI modality; it reached 60.17\% test accuracy (FT) and 55.67\% test accuracy (FE) on PET modality. Notably, the fine-tuned MRI ensemble is lower than the best individual backbone on MRI (MaxViT at 74.00\% from Step~1), indicating that naively concatenating all backbone features without selection can introduce redundancy that does not improve and may dilute classifier performance. This observation motivates the feature-selection step considered next. Applying INCA to the concatenated ensemble yielded accuracy comparable to the raw ensemble (68.67\% vs.\ 68.00\% on MRI and 60.33\% vs.\ 60.17\% on PET under fine-tuning), with small differences in either direction across settings, and it provides the joint-space selection mechanism exploited in the multimodal fusion of Step~3.

\begin{figure}[htbp]
\centering
\includegraphics[width=0.75\textwidth]{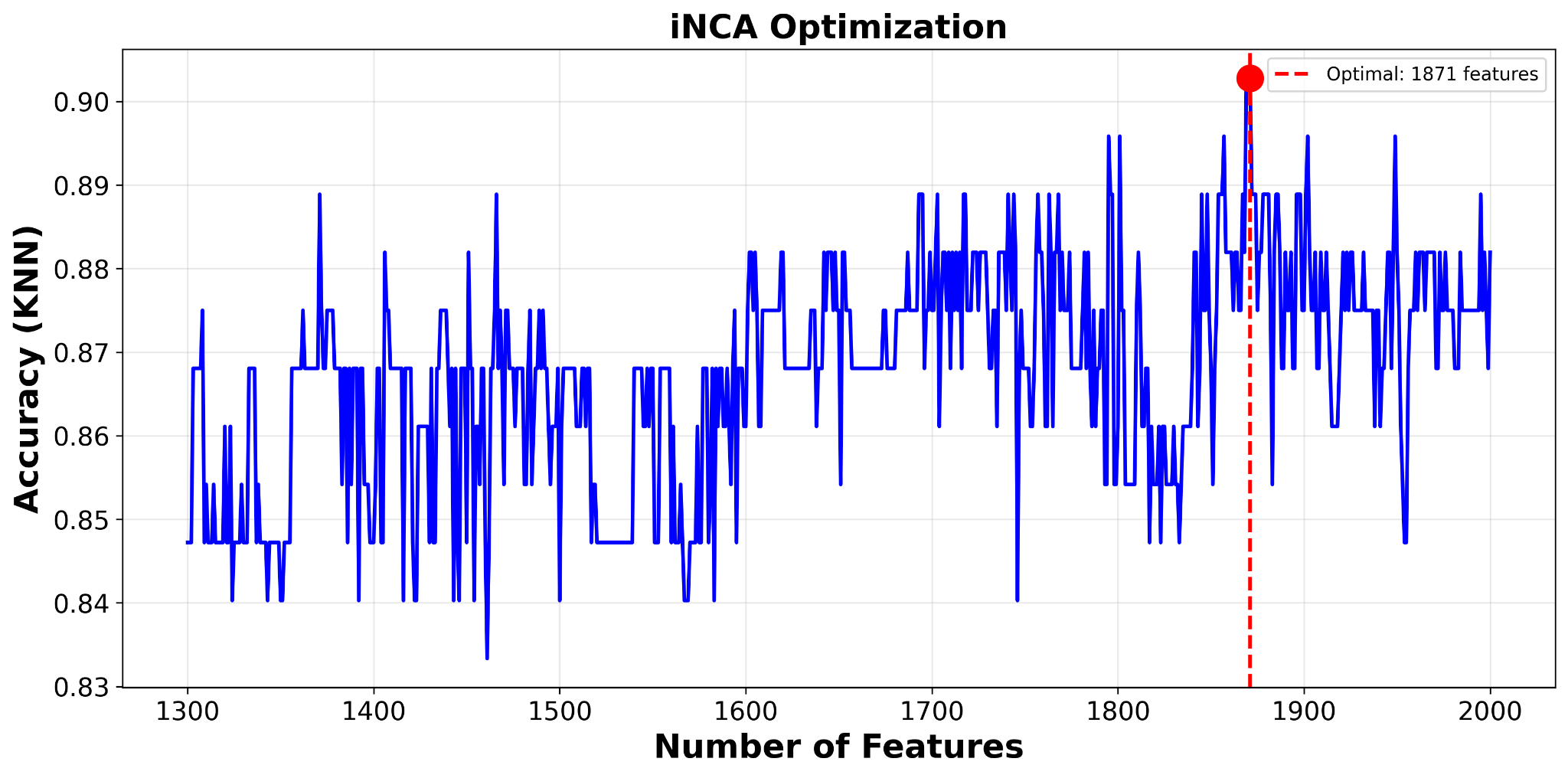}
\caption{$k$-NN classification accuracy as a function of the number of features retained during INCA optimization for a single-modality ensemble (2048 dimensions). The optimal subset is identified at 1871 features on MRI (accuracy $\approx 0.905$), illustrating convergence to a discriminative, compact feature representation.}\label{fig:inca_opt}
\end{figure}

As part of Step~2, Figure~\ref{fig:inca_opt} shows the INCA optimization curve, plotting $k$-nearest neighbor ($k$-NN) classification accuracy as a function of the number of retained features, where the optimal subset is identified at 1871 features on MRI and 1873 on PET (accuracy $\approx 0.905$; about a 9\% reduction from the 2048-dimensional single-modality ensemble). The plotted accuracy ($\approx 0.905$) is the internal $k$-NN selection criterion that INCA optimizes within the training split; it is not a held-out test accuracy (in \ Tables~\ref{tab:step2}--\ref{tab:step3}), and the curve is representative of one fold. This shows how the iterative selection process converges to a compact discriminative feature representation. Hence, the INCA-selected features are a more efficient and effective input for the classifier, which improves the overall performance and reduces the computational complexity.

\subsection{Step 3: Multimodality Fusion Results (5-fold CV)}\label{subsec:step3}

\begin{figure}[htbp]
\centering
\includegraphics[width=0.75\textwidth]{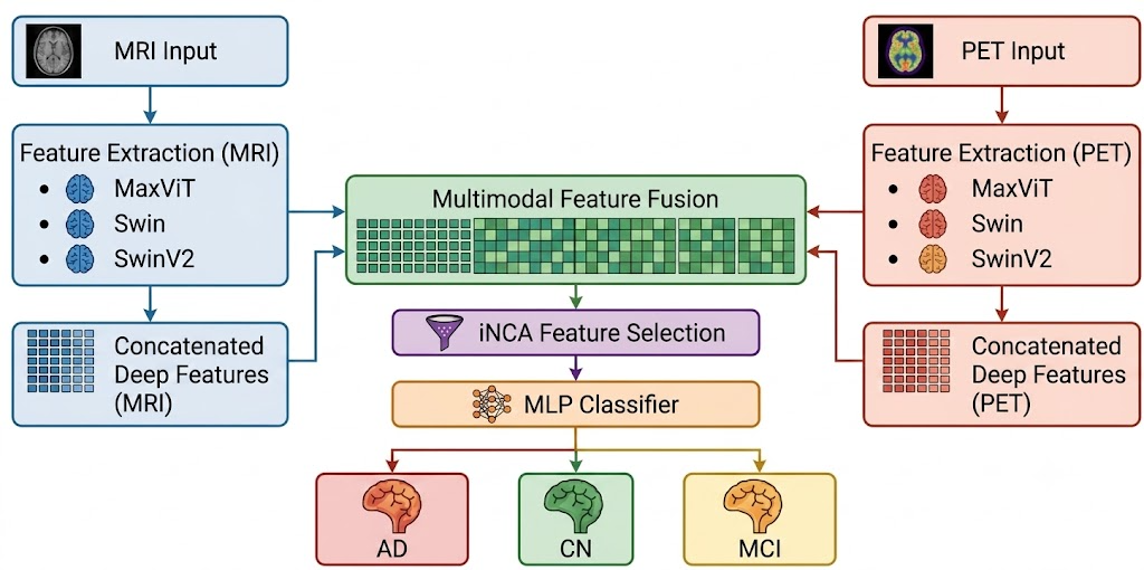}
\caption{Step~3 architecture: a multimodal deep feature-fusion framework in which modality-specific ViT ensembles (Swin, SwinV2, and MaxViT) independently extract and concatenate features from MRI and PET; the features are fused and refined by an INCA feature-selection module, and the selected cross-modal features are classified by an MLP into AD, CN, or MCI.}\label{fig:model3}
\end{figure}

The third step is the central experiment of this study. It assessed the effect of combining MRI and PET features using the proposed multimodal fusion strategy, to see whether using both modalities together results in better classification performance than using either modality alone. The multimodal architecture is shown in Figure~\ref{fig:model3}. Three scenarios were evaluated:
\begin{itemize}
\item \textbf{Scenario 1:} Direct concatenation of ensemble features from both modalities without feature selection.
\item \textbf{Scenario 2:} Concatenation of the ensemble features of both modalities, followed by INCA feature selection after the multimodal concatenation.
\item \textbf{Scenario 3:} The INCA-selected features obtained separately from each modality and concatenated.
\end{itemize}

The 5-fold cross-validation results in Table~\ref{tab:step3} show that the fusion of MRI and PET outperforms the single-modality \emph{ensembles} in all scenarios; the best multimodal configuration (Scenario~2) also exceeds the strongest single backbone (MaxViT on MRI, 74.00\%), although by a small margin in mean accuracy, with the clearer benefit appearing in AUC (S2-FT AUC 0.9265 vs.\ MaxViT-MRI-FT 0.8673). This is consistent with the hypothesis that structural information from MRI and functional information from PET are complementary, and that their integration provides a more discriminative representation for three-class AD classification.

Scenario~2 (multimodal ensemble with INCA feature selection after concatenation) was the best-performing configuration among the three scenarios, which is the main result of this study. Scenario~2 reached an average accuracy of 75.50\% over five folds with fine-tuning, an improvement compared to the single-modality INCA baselines from Step~2 (68.67\% for MRI-only and 60.33\% for PET-only). Its best single fold achieved an accuracy of 93.33\%; the 5-fold mean AUC was 0.9265 (Table~\ref{tab:step3}). With feature extraction, Scenario~2 achieved 65.33\%, which again demonstrated the benefit of fine-tuning for domain adaptation.

Scenario~2 is better because of the feature selection strategy. In Scenario~1, the concatenated raw features from both modalities are fed into the classifier without any selection, i.e.\ the classifier is exposed to redundant and noisy dimensions of the high-dimensional ViT vectors, which increases the risk of overfitting. In Scenario~3, INCA is applied separately to each modality before concatenation, so the selection cannot consider the interactions between modalities. In Scenario~2, we concatenate all features from both modalities and then apply INCA to this joint space. This allows the algorithm to select features based on their joint discriminative power between structural and functional imaging. Of the 4096 fused dimensions, INCA retained 2498 (FE) and 2500 (FT) features in Scenario~2 (about a 39\% reduction), and 3795 (FE) and 4000 (FT) features in Scenario~3.

\begin{table}[htbp]
\caption{Step~3: 5-fold cross-validation results for the multimodal (MRI + PET) fusion in three scenarios: ensemble only (S1), INCA after concatenation (S2), and preselected INCA (S3) for three-class classification with FE and FT. Best configuration in bold.}\label{tab:step3}
\centering
\begin{tabular}{llccc}
\toprule
Scenario & Setting & Accuracy & F1-score & AUC \\
\midrule
S1: Ensemble         & FE & $0.6517 \pm 0.1506$ & $0.6229 \pm 0.1810$ & $0.7956 \pm 0.1266$ \\
S1: Ensemble         & FT & $0.7050 \pm 0.1906$ & $0.6748 \pm 0.2135$ & $0.8905 \pm 0.0875$ \\
S2: INCA             & FE & $0.6533 \pm 0.1270$ & $0.6246 \pm 0.1548$ & $0.8059 \pm 0.0736$ \\
\textbf{S2: INCA}    & \textbf{FT} & $\mathbf{0.7550 \pm 0.1303}$ & $\mathbf{0.7475 \pm 0.1360}$ & $\mathbf{0.9265 \pm 0.0727}$ \\
S3: Preselected INCA & FE & $0.6517 \pm 0.1497$ & $0.6235 \pm 0.1787$ & $0.8026 \pm 0.1063$ \\
S3: Preselected INCA & FT & $0.7217 \pm 0.1796$ & $0.7117 \pm 0.1832$ & $0.8917 \pm 0.0901$ \\
\bottomrule
\end{tabular}
\end{table}

\begin{figure}[htbp]
\centering
\includegraphics[width=0.85\textwidth]{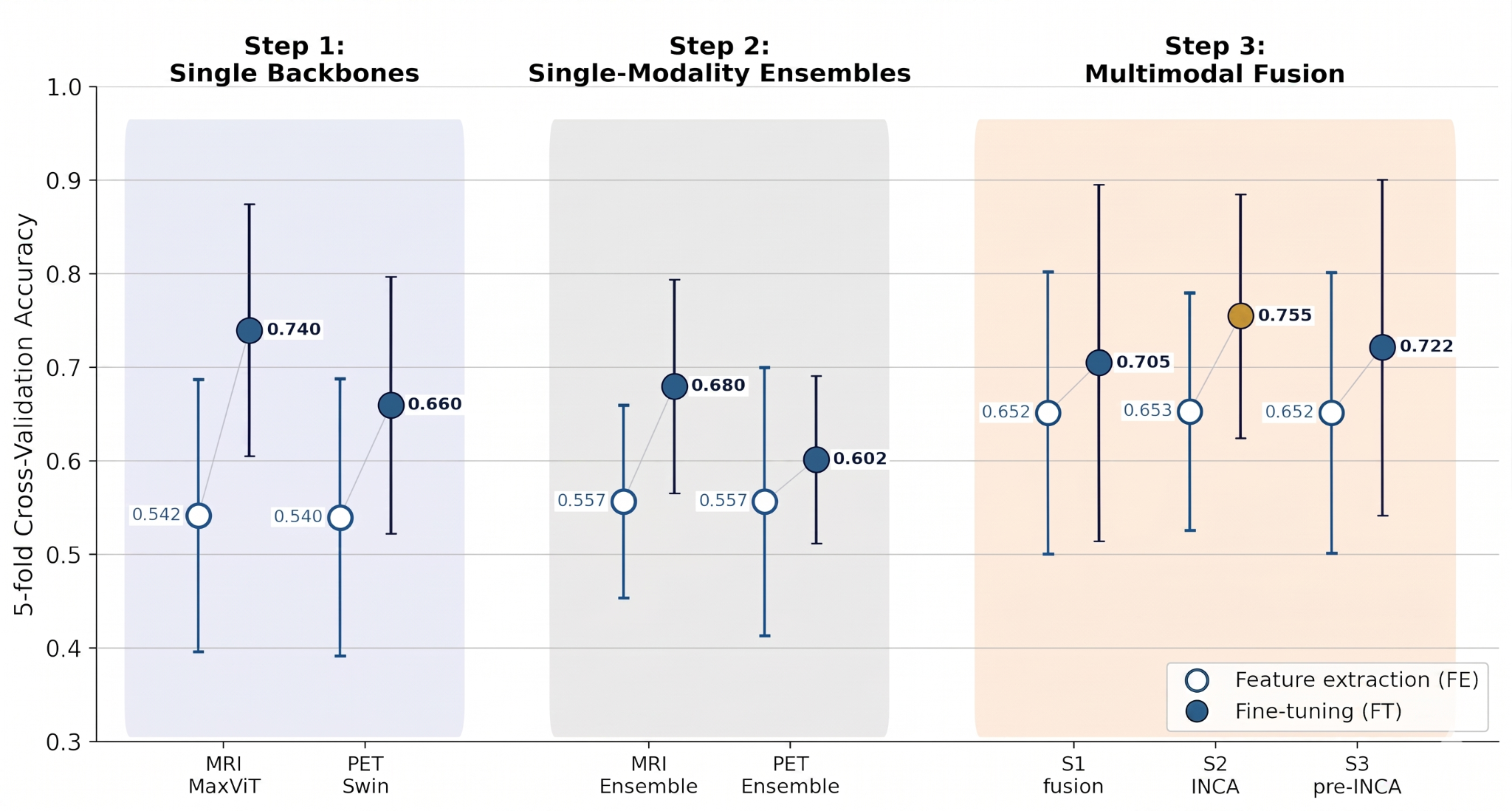}
\caption{Accuracy progression across the three-step study under frozen feature extraction (FE; open markers, dashed) and fine-tuning (FT; filled markers). Markers are 5-fold means, and whiskers are $\pm 1$~SD (not confidence intervals); faint dots are the individual fold values for the FT runs. The Step-2 single-modality ensemble (68.00\%) falls below the best single backbone, motivating feature selection, while the Step-3 multimodal fusion (S2-FT, 75.50\%; best of five folds 93.33\%) is the strongest configuration.}\label{fig:progression}
\end{figure}

The numerical results in Tables~\ref{tab:step1}--\ref{tab:step3} are summarized graphically in Figure~\ref{fig:progression} to expose the fold-to-fold variability of the 30-participant cohort. For each model the figure reports both training strategies (FE, open markers; FT, filled markers), with points showing the 5-fold mean accuracy and whiskers showing $\pm 1$ standard deviation. The figure makes two patterns visible: fine-tuning lies above feature extraction in almost all settings, and the error bars of the top configurations overlap substantially, so the differences between the best single backbone (MaxViT-MRI, 0.740) and the best multimodal model (S2, 0.755) should be read with care given the small dataset.

\begin{figure}[htbp]
\centering
    \includegraphics[width=0.80\linewidth]{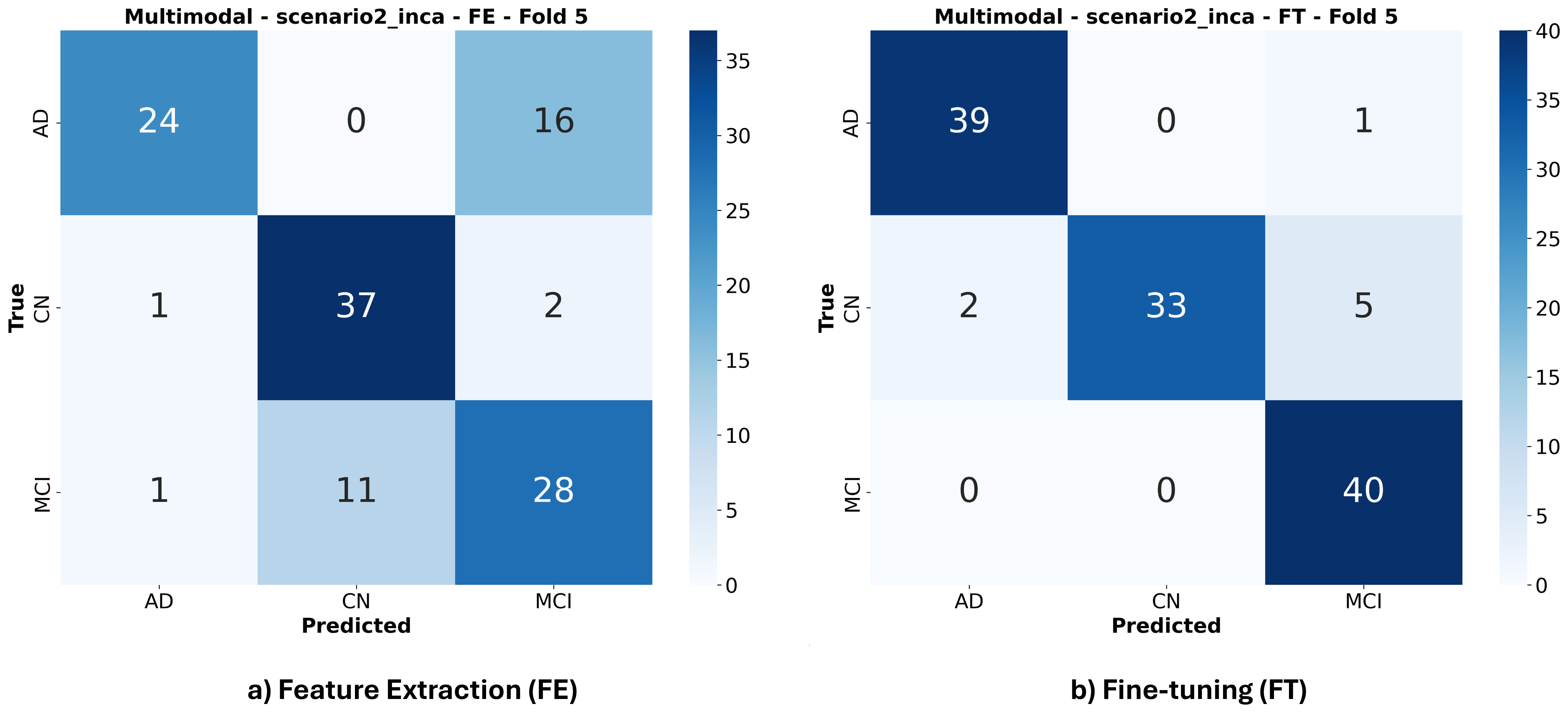}
    \caption{Confusion matrices for the best-performing fold of Scenario 2 under feature extraction (a) and fine-tuning (b) for the three-class AD/CN/MCI task. Under feature extraction, the model reaches 89 correct predictions out of 120 (AD 24, CN 37, MCI 28), with most errors being AD slices predicted as MCI. Under fine-tuning, the model reaches 112 correct out of 120 (AD 39, CN 33, MCI 40), corresponding to the 93.33\% best-fold accuracy.}\label{fig:mmdfg_cm}
\end{figure}

\begin{figure}[htbp]
\centering
    \includegraphics[width=0.90\linewidth]{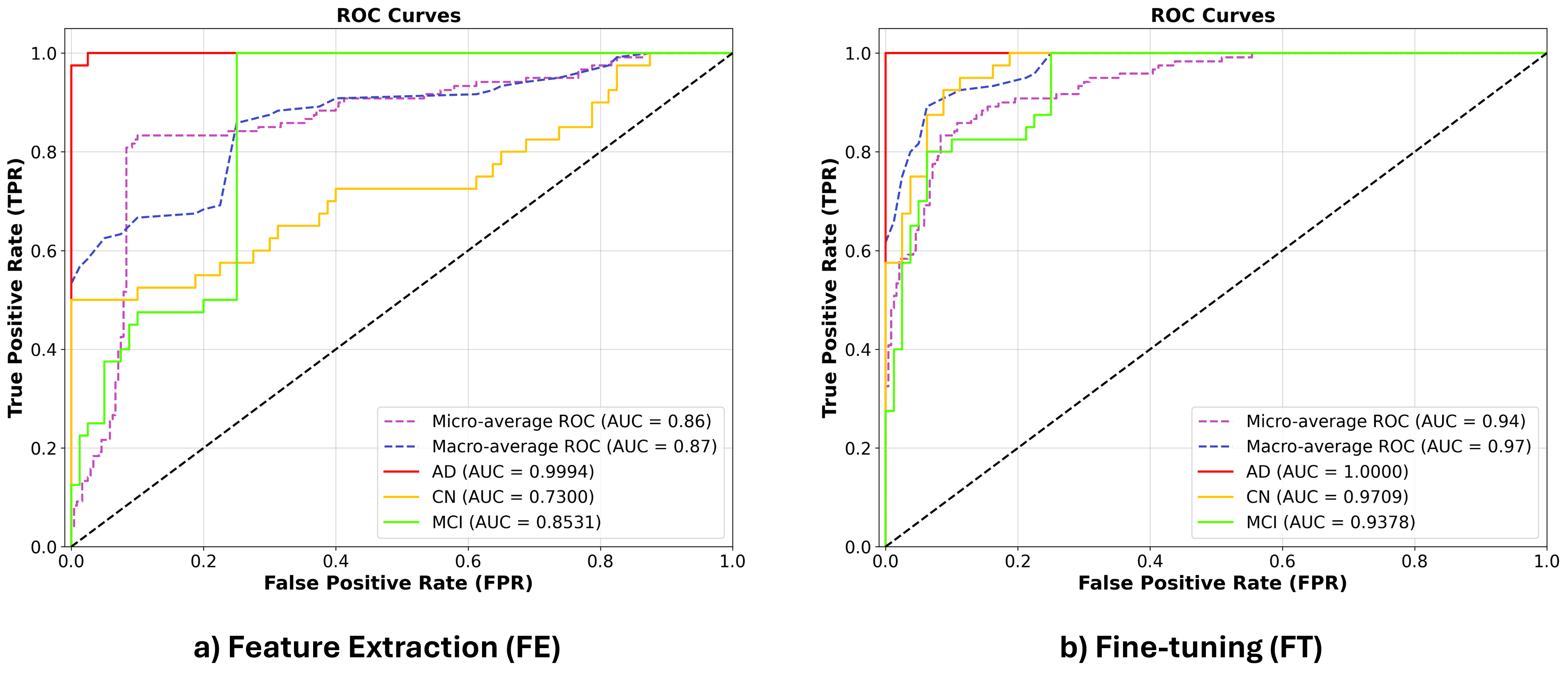}
    \caption{The ROC curves with per-class AUC values for Scenario 2 under feature extraction (a) and fine-tuning (b). In feature extraction, the per-class AUCs are 0.9994 (AD), 0.7300 (CN), and 0.8531 (MCI) with a macro-average of 0.87. After fine-tuning, they reach 1.0000 (AD), 0.9709 (CN), and 0.9378 (MCI), with a macro-average of 0.97.}\label{fig:mmdfg_roc}
\end{figure}

\begin{figure}[htbp]
\centering
    \includegraphics[width=0.85\linewidth]{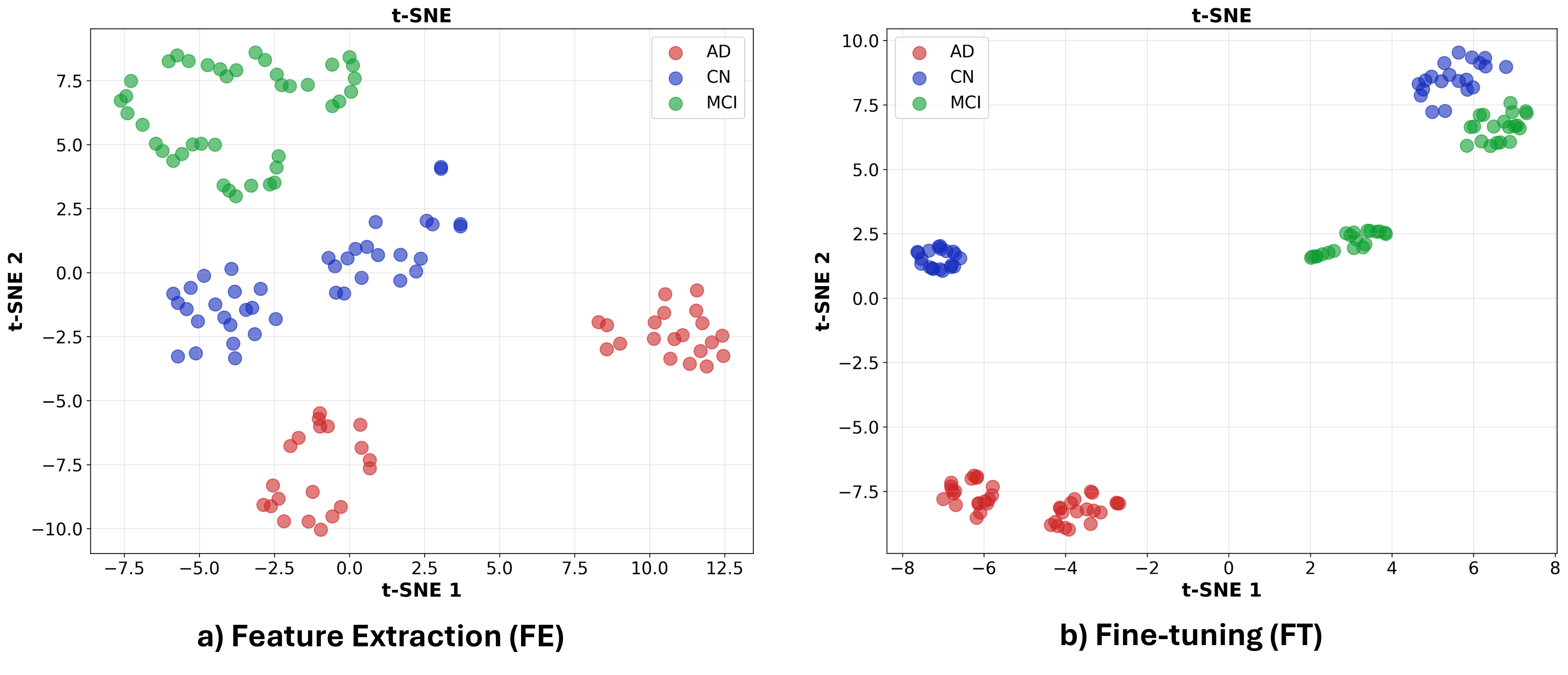}
    \caption{Two-dimensional t-SNE projections of the iNCA-selected Scenario 2 features under feature extraction (a) and fine-tuning (b). The fine-tuning projection shows three well-separated clusters for AD, CN and MCI classes. The feature-extraction projection shows more overlap, especially between CN and MCI clusters.}\label{fig:mmdfg_tsne}
\end{figure}

The per-class behavior of Scenario~2 is illustrated in Figures~\ref{fig:mmdfg_cm}, \ref{fig:mmdfg_roc}, and \ref{fig:mmdfg_tsne}. In Figure~\ref{fig:mmdfg_cm}, the confusion matrices for the best-performing fold of Scenario~2 under feature extraction (a) and fine-tuning (b) are shown. Under feature extraction, the model correctly predicts 89 out of 120 slices (AD 24, CN 37, MCI 28), with most errors being AD slices predicted as MCI. Under fine-tuning, the model correctly predicts 112 out of 120 slices (AD 39, CN 33, MCI 40), corresponding to a best-fold accuracy of 93.33\%. The confusion matrices illustrate the improved classification performance achieved through fine-tuning, particularly in reducing misclassifications between AD and MCI. A confusion matrix is a useful tool for visualizing the performance of a classification model, as it shows the number of true positive, true negative, false positive, and false negative predictions for each class. In this case, the confusion matrices highlight the model's ability to distinguish between the three classes (AD, CN, and MCI) and demonstrate the effectiveness of fine-tuning in improving classification accuracy.

The receiver operating characteristic (ROC) curves for Scenario 2 under feature extraction and fine-tuning are shown in Figure \ref{fig:mmdfg_roc}. The per-class AUC values are shown in the legend. For feature extraction, the AUCs are 0.9994, 0.7300, and 0.8531 for AD, CN, and MCI, respectively, with a macro-average of 0.87. Under fine-tuning, the AUCs rise to 1.0000 for AD, 0.9709 for CN, and 0.9378 for MCI, with a macro-average of 0.97. The ROC curves show that the discriminative ability of the model has increased after fine-tuning. All three classes have higher AUC values, which shows that the model is better at separating the classes. The ROC curve is a plot of the true positive rate (sensitivity) against the false positive rate (1 - specificity) at different threshold settings and the AUC is a single scalar value summarizing the overall performance of the model across all thresholds. In this case, the significant increase in AUC values after fine-tuning demonstrates the enhanced ability of the model to correctly classify the three classes, particularly in distinguishing CN from AD and MCI, which is often the most challenging aspect of dementia classification.

Figure \ref{fig:mmdfg_tsne} shows the two-dimensional t-SNE projections of the iNCA-selected features of Scenario 2 under feature extraction and fine-tuning. The t-SNE projections show that for feature extraction, features of the three classes (AD, CN and MCI) are more mixed, with some overlap between the CN and MCI groups. In contrast, under fine-tuning, the features form three well-separated clusters corresponding to each class, indicating that fine-tuning has enhanced the discriminative power of the features and improved the model's ability to distinguish between AD, CN, and MCI. The t-SNE (t-distributed stochastic neighbor embedding) is a dimensionality reduction technique that is particularly effective for visualizing high-dimensional data in a lower-dimensional space while preserving local structure. In this case, the t-SNE projections provide a visual representation of how well the selected features can separate the three classes, with clearer separation after fine-tuning indicating better feature representations for classification.

In summary, the main contribution of the multimodal-DFG in Step~3 is Scenario~2: multimodal ViT ensemble features with post-concatenation INCA feature selection under fine-tuning achieve the best overall performance for three-class AD classification (average accuracy 75.50\%, SD 13.03, across five folds; best of five folds 93.33\%). This shows the benefit of jointly selecting features from multiple modalities rather than considering each modality separately.

\subsection{Comparison with the Literature}\label{subsec:literature}

Table~\ref{tab:literature} provides a comparison of Multimodal-DFG with prior multimodal AD classification studies for context. Due to differences in dataset size, number of subjects, classification task (binary vs.\ three-class), and evaluation protocol, direct comparison across studies is difficult. Most previous studies have been reported on binary tasks (e.g.,\ AD vs.\ CN or CN vs.\ MCI), where accuracy is generally higher because only two groups must be separated. Our study addresses the more challenging three-class task (AD vs.\ CN vs.\ MCI).

Kong et al.\ \cite{kong2022multimodal} reported 87.67\% accuracy on 370 subjects, and Song et al.\ \cite{song2021effective} reported 71.52\% accuracy on 381 subjects in the three-class results reported by others. The multimodal-DFG achieves an average accuracy of 75.50\% in 5-fold cross-validation (Scenario~2). Kong et al.\ report a higher three-class accuracy on a substantially larger cohort, and because the datasets, cohort sizes, and evaluation protocols differ, these numbers are not directly comparable; we therefore do not claim state-of-the-art accuracy. Instead, the contribution of this study is a rigorous, leakage-controlled pipeline, and we emphasize the internal benchmarks reported here: the multi-backbone ViT ensemble with INCA-based multimodal feature selection, evaluated under strict patient-level 5-fold splits, consistently improves over the single-modality ensembles. Note also that the multi-class entry for Liu et al.\ in Table~\ref{tab:literature} is a four-class result (53.79\%), whereas the other multi-class entries and our own result are three-class, so that column should not be read as a like-for-like ranking.

\begin{table}[htbp]
\caption{Comparison of results with the literature. Accuracies are reported for the binary CN vs.\ AD and CN vs.\ MCI tasks and, when available, for the multi-class task (number of classes indicated in parentheses).}
\centering
\begin{tabular}{llcccc}
\toprule
Method & Year & Fusion & CN vs.\ AD & CN vs.\ MCI & Multi-class \\
\midrule
Liu et al.\ \cite{liu2014hierarchical}      & 2014 & Input fusion  & 91.40\% & 82.10\% & 53.79\% (4-class) \\
Song et al.\ \cite{song2021effective}      & 2021 & Input fusion  & 94.11\% & 85.00\% & 71.52\% (3-class) \\
Kong et al.\ \cite{kong2022multimodal}      & 2022 & Input fusion  & 93.21\% & 86.52\% & 87.67\% (3-class) \\
Suk et al.\ \cite{suk2014hierarchical}      & 2014 & Single-level  & 95.35\% & 85.67\% & --- \\
Zhang et al.\ \cite{zhang2019multi}    & 2019 & Single-level  & 98.47\% & 85.74\% & --- \\
Abdelaziz et al.\ \cite{abdelaziz2021alzheimer} & 2022 & Single-level & 98.24\% & 94.59\% & --- \\
\textbf{Our multimodal-DFG}                 & ---  & \textbf{Feature fusion} & --- & --- & \textbf{75.50\% (3-class)} \\
\bottomrule
\end{tabular}
\label{tab:literature}
\end{table}

\section{Discussion}\label{sec:discussion}
The experimental results offer a number of insights into automated AD diagnosis using multimodal neuroimaging.

The most important finding is that multimodal fusion of MRI and PET features with INCA-based feature selection (Scenario~2) achieves a 75.50\% 5-fold average accuracy with fine-tuning, which is higher on average than the 68.67\% (MRI-only) and 60.33\% (PET-only) INCA baselines. The cross-modal features selected from the combined multimodal space encode complementary structural-functional signatures, consistent with the clinical picture in which MRI captures structural changes such as atrophy and PET captures functional changes such as metabolic decline. 

Fine-tuning outperformed frozen feature extraction in almost all backbones, modalities, and fusion scenarios (the sole exception being SwinV2 on PET), with gains of roughly 4--21 percentage points in average accuracy. This is in line with the broader transfer learning literature and demonstrates the value of domain adaptation: allowing the backbones to update their weights on neuroimaging data produces more useful, domain-specific features. 

The INCA feature selector was central to the framework's success. Without effective selection, the classifier can be overwhelmed by redundant and noisy dimensions, as observed in Step~2, where the raw ensemble concatenation performed worse than the best individual backbone. The INCA reduced the dimensionality to a compact subset and preserved discriminative information: for example, 1871 features on the single-modality MRI ensemble (from 2048) and 2500 in the multimodal Scenario~2 under fine-tuning (from 4096).

The dataset is relatively small (30 patients, 10 per class, 600 images). The small sample size may contribute to the relatively high standard deviations across folds and may limit generalizability. Furthermore, the use of 2D axial slices rather than 3D volumes reduces the spatial information. We also did not perform formal significance testing, and the 5-fold accuracy differences between the top configurations fall within overlapping $\pm$SD bands, so these differences should be interpreted with corresponding caution. Finally, the three-class task is inherently more difficult than binary tasks, which should be taken into consideration when comparing with studies that report only binary accuracy. Within these constraints, Multimodal-DFG and especially Scenario~2 show that combining multiple ViT architectures with effective cross-modal feature selection improves AD classification.

\section{Conclusion}\label{sec:conclusion}

In this study, we proposed a multimodal deep feature-generation framework (Multimodal-DFG) for three-class Alzheimer's disease classification using 2D MRI and PET images from the ADNI dataset. The framework consists of three pretrained ViT backbones (Swin, SwinV2, and MaxViT) for extracting deep features from each modality, followed by multimodal feature fusion, INCA feature selection, and classification using an MLP. 

The framework demonstrated favorable results compared to single-modality baselines under 5-fold cross-validation with strict patient-level splits. The key finding is that multimodal fusion with INCA feature selection (Scenario~2) achieved a 5-fold average accuracy of 75.50\% (SD 13.03; best of five folds 93.33\%) and a 5-fold mean AUC of 0.9265 with fine-tuning, outperforming the MRI-only (68.67\%) and PET-only (60.33\%) INCA baselines. In all scenarios, fine-tuning was better than frozen feature extraction. By applying INCA to the combined multimodal feature space, more effective cross-modal feature selection was achieved than with modality-independent alternatives. Rather than claiming state-of-the-art accuracy, these results show that the proposed framework is a useful computational approach to three-class AD classification within a rigorous, leakage-controlled, patient-level evaluation. 

Several directions can extend this work. First, larger datasets with more patients and imaging sessions would improve robustness and generalizability. Second, the framework could be extended to 3D volumetric processing using 3D ViT architectures \cite{tang2022self,hatamizadeh2022unetr}, which may capture spatial information not available in 2D slices. Third, additional modalities, including CT, fMRI, and DTI, could further enrich the multimodal representation. Finally, the combination of clinical text (e.g.,\ patient reports and cognitive scores) with large language model (LLM) and vision-language model (VLM) in a single framework \cite{singhal2023large,moor2023foundation}, as well as validation on multi-site and multi-scanner data, would help to evaluate generalizability across imaging protocols and populations.
\section*{Acknowledgments}


\adni{Data collection and sharing for the Alzheimer's Disease Neuroimaging Initiative (ADNI) is funded by the National Institute on Aging (National Institutes of Health Grant U19 AG024904). The grantee organization is the Northern California Institute for Research and Education. In the past, ADNI has also received funding from the National Institute of Biomedical Imaging and Bioengineering, the Canadian Institutes of Health Research, and private sector contributions through the Foundation for the National Institutes of Health (FNIH) including generous contributions from the following: AbbVie, Alzheimer's Association; Alzheimer's Drug Discovery Foundation; Araclon Biotech; BioClinica, Inc.; Biogen; Bristol-Myers Squibb Company; CereSpir, Inc.; Cogstate; Eisai Inc.; Elan Pharmaceuticals, Inc.; Eli Lilly and Company; EuroImmun; F. Hoffmann-La Roche Ltd and its affiliated company Genentech, Inc.; Fujirebio; GE Healthcare; IXICO Ltd.; Janssen Alzheimer Immunotherapy Research \& Development, LLC.; Johnson \& Johnson Pharmaceutical Research \& Development LLC.; Lumosity; Lundbeck; Merck \& Co., Inc.; Meso Scale Diagnostics, LLC.; NeuroRx Research; Neurotrack Technologies; Novartis Pharmaceuticals Corporation; Pfizer Inc.; Piramal Imaging; Servier; Takeda Pharmaceutical Company; and Transition Therapeutics.}

\bibliographystyle{unsrt}  
\bibliography{references}

\end{document}